\documentclass[lettersize,journal]{IEEEtran}

\usepackage{amsmath,amsfonts,amssymb}
\usepackage{bm}
\usepackage{braket}
\usepackage{cite}

\usepackage{gensymb}

\usepackage[table]{xcolor} 
\usepackage{booktabs}
\usepackage{multirow}
\usepackage{array}
\usepackage{makecell}
\usepackage{adjustbox}
\usepackage{colortbl}
\usepackage{hhline}
\usepackage{threeparttable}

\usepackage{algorithm}
\usepackage{algcompatible}

\usepackage{graphicx}
\usepackage{tikz}
\usepackage{subcaption}
\usepackage{algorithm}
\usepackage[noend]{algpseudocode}

\usepackage{url}
\usepackage{hyperref}
\usepackage{cleveref}
\usepackage{microtype}
\usepackage{underscore}

\definecolor{MyBlue4}{HTML}{455D99}
\definecolor{MyRed5}{HTML}{8092c4}
\definecolor{MyGreen4}{HTML}{EBA1A8}

\begin{document}

\title{Flow-Driven Multi-Property Optimization with Preference-Conditioned Hypernetworks for Novel Crystal Material Discovery}
\author{
Zhenzhong Wang,~\IEEEmembership{Member, IEEE},
Lu Qiu, 
Jon Garibaldi,~\IEEEmembership{Fellow,~IEEE,}
Min Jiang$^{\star}$,~\IEEEmembership{Fellow, IEEE}

\IEEEcompsocitemizethanks{\IEEEcompsocthanksitem

Zhenzhong Wang, Lu Qiu, and Min Jiang are with the School of Informatics, Xiamen University, Xiamen 361005, Fujian, P.R. China. (e-mail: zhenzhongwang@xmu.edu.cn; luqiu@stu.xmu.edu.cn; minjiang@xmu.edu.cn).\textit{(Zhenzhong Wang and Lu Qiu contributed equally to this work.)}\textit{($\star$Corresponding author: Min Jiang.)}

Jon Garibaldi is with the School of Computer Science, University of Nottingham Ningbo China, China (e-mail: jon.garibaldi@nottingham.edu.cn).
	}	
}

\maketitle

\begin{abstract}

Crystalline materials underpin technological advances in numerous fields, yet discovering candidates that simultaneously satisfy multiple desired properties remains challenging. Deep generative models can learn from massive material data, but they are typically trained for a single property objective or a fixed weighted combination of objectives. As a result, they struggle to balance multiple property trade-offs. Multi-objective optimization algorithms, in contrast, promote diversity along the Pareto front, but they lack physics-informed or data-driven priors, leading to low search efficiency and structurally invalid candidates. 
To mitigate this gap, we propose a learning-enhanced multi-objective optimization framework for crystal material discovery, in which a flow-based generative model is devised as an offspring-generation operator that is injected with data and physical priors. Specifically, a preference-conditioned hypernetwork is developed to map property preference vectors to flow-model weights, enabling a single model to adapt to diverse property trade-offs without training separate models for each preference. In addition, we incorporate physical priors—crystallographic symmetry—into the search strategy to enforce symmetry constraints, thereby enhancing structural validity. Extensive experiments on multi-property optimization, structural and compositional constraints, and supply-chain risk minimization demonstrate that our framework generates crystal structures with high validity and novelty while maintaining controllability under physical constraints and multiple property targets.

\end{abstract}


\section{Introduction}

Crystalline materials, characterized by spatial periodicity, symmetry constraints, and a combinatorially large space of elemental compositions, exhibit diverse physicochemical properties that underpin technological advances in numerous fields, including energy storage, catalysis, and semiconductors~\cite{wang2024crystalline,wang2024comprehensive,ock2024multimodal}. Crystal material discovery aims to explore the vast chemical space of material compositions and structures to identify candidates with target physicochemical properties. Traditional approaches rely on trial-and-error experimentation: Candidate structures are first hypothesized based on prior knowledge and chemical principles, then synthesized and characterized. This process repeats until desired materials are found. Such pipelines suffer from low efficiency, limiting the pace of new material development.

\begin{figure}[t]
  \centering
  \includegraphics[width=0.43\textwidth]{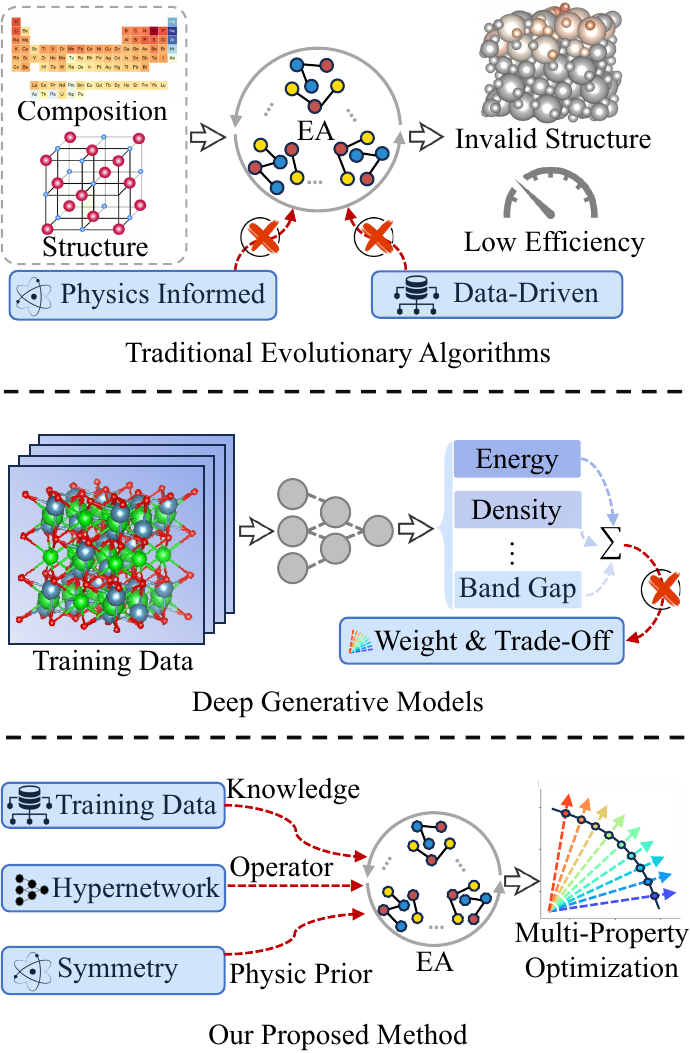}
  \caption{A comparison between our proposed method and existing paradigms.}
  \label{fig:flowEAintro}
  \vspace{-0.5cm}
\end{figure}

Recently, machine learning has provided efficient alternatives for molecular and materials discovery~\cite{wang2026explainable,wang2026endowing,zheng2025large,cavanagh2026smileyllama,jung2023surfaceadsorbateopt,wang2026learning,wang2026distilling,11200037,10595522,10494027}. Existing approaches can be generally categorized into two major branches. Early work adopted optimization algorithms to explore the combinatorial space of compositions and structures~\cite{zhang2025emerging,le2016discovery,wei2015combinatorial}. Nevertheless, these early efforts fail to incorporate physics-informed or data-driven priors. As shown in the upper panel of Fig. \ref{fig:flowEAintro}, they ignore the inherent symmetries of crystalline systems and rely on brute-force searching schemes. Such designs easily produce structurally invalid candidates. Moreover, these methods cannot properly leverage knowledge from existing material datasets, forcing each new search to start from scratch without accumulating prior experience.

In recent years, deep generative models have emerged as powerful alternatives. Approaches based on variational autoencoders, generative adversarial networks, and diffusion models have demonstrated impressive capability in learning the distributions of known structures and generating new samples~\cite{jiao2024space,jiao2023crystal,zhao2023physics,bengio2021flow,ren2022invertible,cao2025space,zeni2025generative}. More notably, several works have integrated them as generative operators into optimization pipelines to promote search efficiency. For example, ChatDrug uses a large language model (LLM) to iteratively refine molecules through dialogue, employing a prompt module, a retrieval and feedback module, and a conversation module for drug editing~\cite{liu2024conversational}. Lamole leverages explainable LLMs to identify key substructures governing molecular properties, and integrates the LLMs into an evolutionary algorithm (EA) that steers molecules toward target properties by editing these substructures~\cite{wang2026explainable}. MOLLEO incorporates chemistry-aware LLMs into EAs by redesigning crossover and mutation operations using LLMs pretrained on large-scale chemical corpora, thereby accelerating the optimization process~\cite{wang2025efficient}.

Despite their promise, these generative models that serve as offspring-generation operators are typically trained for a single property objective or a fixed weighted combination of objectives, as shown in the middle panel of Fig. \ref{fig:flowEAintro}. Consequently, they struggle to balance multiple property trade-offs, and covering different trade-offs requires separate models for each weight, limiting efficiency and diversity.
In addition, generative optimization methods developed for molecular design are difficult to apply directly to crystal materials discovery. Crystals exhibit intrinsic symmetry constraints that govern structural validity, yet most existing approaches do not explicitly incorporate such physical knowledge into the optimization pipeline, often resulting in invalid structures and low search efficiency.

To mitigate these issues, we propose a learning-enhanced multi-objective optimization framework for crystal material discovery, in which a flow-based generative model is devised as an offspring-generation operator that is injected with both data and physical priors.
For diverse property trade-offs, a preference-conditioned hypernetwork is designed to map preference vectors to flow-model weights, enabling a single flow model to adapt to different preferences without training separate models for each weighted combination. To enforce physical validity, a space group-based search strategy embeds crystallographic symmetry into the search space, so that candidates satisfy symmetry constraints by construction. Together, these components yield a framework that unifies data-driven priors, preference-adaptive generation, physical constraints, and multi-objective Pareto search. The main contributions are summarized as follows:

\begin{enumerate}

    \item We propose a learning-enhanced multi-objective optimization framework for crystal materials discovery that combines preference-conditioned distribution learning with Pareto-based search. By sampling promising crystal structures under diverse property preferences, the framework steers the search toward chemical-space regions corresponding to different property trade-offs.

    \item We introduce a preference-conditioned hypernetwork for multi-property optimization. Unlike weighted-combination approaches that require separate models for each preference, our devised single hypernetwork takes preference vectors as the condition and dynamically generates corresponding flow models adapted to different property preferences, allowing efficient exploration of trade-offs among multiple target properties.

    \item We introduce a space group-based search strategy that embeds crystallographic symmetry constraints into the generative process itself. In contrast to methods that enforce validity through post-hoc corrections, our approach produces physically admissible structures from the outset.
    
    \item Extensive experiments on multi-property optimization, structural and compositional constraints, and supply chain risk minimization show that our framework generates valid, novel crystals with precise controllability over physical constraints and multiple target properties.

\end{enumerate}

\section{Preliminaries}

\begin{figure*}[t]
  \centering
  \includegraphics[width=\textwidth]{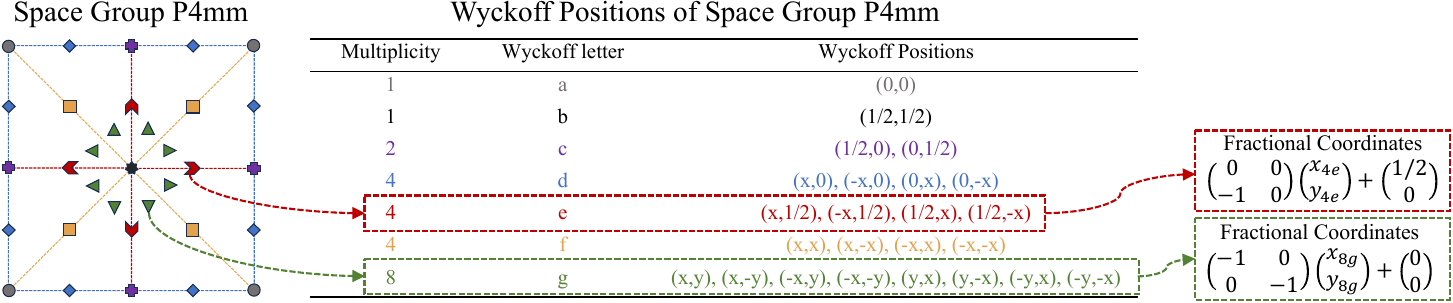}
  \caption{We utilize the 2D plain group P4mm as a toy example to demonstrate the relationship between space group, Wyckoff position, and fractional coordinates. The spatial symmetry of crystalline materials is formally characterized by space groups, of which there are 230 types in total. For a given space group, the allowed atomic positions are prescribed by a set of Wyckoff positions, each associated with a distinct Wyckoff letter. Atoms assigned to the same Wyckoff letter must be identical, and their fractional coordinates are determined directly by the corresponding Wyckoff positions.}
  \label{fig:datarep}
\end{figure*}

\subsection{Data Representations}
We introduce two widely utilized coordinate systems, namely the Cartesian coordinate system and the fractional coordinate system. These two coordinate systems are fundamental tools for representing the geometric configuration of crystalline materials. A comprehensive and detailed introduction to crystal data representations can be referred to the review~\cite{wang2024crystalline}.

\textbf{Cartesian Coordinate System}. A crystalline material can be formally represented as $\mathbf{M}=(\mathbf{A},\mathbf{X},\mathbf{L})$, where $\mathbf{A}=[\boldsymbol{a}_1,\boldsymbol{a}_2,\cdots,\boldsymbol{a}_n]^T\in\mathbb{R}^{n\times d_a}$ denotes the atom feature matrix for $n$ atoms within a unit cell, with $\boldsymbol{a}_{i}\in\mathbb{R}^{d_{a}}$ representing the $d_{a}$-dimensional feature vector of an individual atom, such as the atomic type. The matrix $\mathbf{X}=[\boldsymbol{x}_{1},\boldsymbol{x}_{2},\cdots,\boldsymbol{x}_{n}]^{T}\in\mathbb{R}^{n\times3}$ represents the 3D Cartesian coordinates of $n$ atoms within a unit cell, where $\boldsymbol{x}_i\in\mathbb{R}^3$ specifies the Cartesian coordinates of each atom. The repeated patterns of a crystal material can be described by 
the lattice matrix $\mathbf{L}=[\boldsymbol{l}_{1},\boldsymbol{l}_{2},\boldsymbol{l}_{3}]\in\mathbb{R}^{3\times3}$, where $\boldsymbol{l}_{1}$, $\boldsymbol{l}_{2}$, and $\boldsymbol{l}_{3}$ are a set of basis vectors in the 3D Euclidean space. The unit cell repeats itself along three basis vector directions to form a complete crystal. 
Finally, a complete crystal can be represented as $(\hat{\mathbf{A}}, \hat{\mathbf{X}})=\{(\hat{\boldsymbol{a}_{i}}, \hat{\boldsymbol{x}}_i)|\hat{\boldsymbol{x}}_i=\boldsymbol{x}_i+k_1\boldsymbol{l}_1+k_2\boldsymbol{l}_2+k_3\boldsymbol{l}_3, \hat{\boldsymbol{a}_{i}}=\boldsymbol{a}_{i},k_1,k_2,k_3\in\mathbb{Z},i\in\mathbb{Z},1\leq i\leq n\}$. The integers $k_i$ and $l_i$ represent all possible atomic positions in the periodic lattice.

\textbf{Fractional Coordinate System}. Instead of describing atomic positions in the Euclidean space directly, the fractional coordinate system uses the lattice basis vectors $\mathbf{L}=[\boldsymbol{l}_{1},\boldsymbol{l}_{2},\boldsymbol{l}_{3}]\in\mathbb{R}^{3\times3}$ as the coordinate basis. The position of the $i$-th atom is represented by a fractional coordinate vector \textcolor{black}{$\boldsymbol{f_{i}}=[f_{i,1},f_{i,2},f_{i,3}]^{\top}\in[0,1)^{3}$}. The corresponding Cartesian coordinate vector can be expressed as 
$\boldsymbol{x}_{i}=\sum_j f_{i,j}\boldsymbol{l}_{j}$, where $j=1,2,3$. Therefore, a crystal $\mathbf{M}$ can be represented as $\mathbf{M} = (\mathbf{A}, \mathbf{F}, \mathbf{L})$, where $\mathbf{F}=[\boldsymbol{f}_1,\cdots,\boldsymbol{f}_n]^{T}\in[0,1)^{n\times 3}$ represents the fractional coordinates of all atoms in the unit cell.

Compared with the Cartesian coordinate system, the fractional coordinate system provides several advantages for representing crystalline materials. First, fractional coordinates naturally encode the periodicity of the crystal lattice, since atomic positions are expressed relative to the unit cell rather than in an absolute Euclidean frame. Second, the fractional coordinate representation serves as the foundation for defining crystal symmetries, in crystallography, symmetry is most naturally expressed in the fractional coordinate system. How symmetry encoded is presented in the following part.

\textbf{Space Group and Wyckoff Positions}. While fractional coordinates provide a compact description of atomic positions relative to the lattice basis, they do not explicitly characterize the symmetry of a crystal. The lattice matrix $\mathbf{L}$ and fractional coordinates $\mathbf{F}$ together determine a crystal structure, whose geometric regularity can be further described by its space group. 
When we rotate and translate the 3D crystal structures in the 3D space, certain rotation angles and translation distances can map a crystal structure back onto itself due to the inherent symmetry of the structure. These specific rotation and translation transformations are collectively defined as space groups. Specifically, the space group is a discrete subgroup of the Euclidean group $\mathrm{E}(3)$, comprising translations, rotations, inversion, reflections, screw axes operations, and glide planes operations.
Given a group $g\in\mathrm{E}(3)$, a crystal $\mathbf{M}$ is recognized to be symmetric with respect to $g$ if $g\cdot\mathbf{M}= \mathbf{M}$ (the symbol $=$ here refers to the equivalence between geometric structures). 
The set of all possible $g$ constitutes the space group of $\mathbf{M}$, and the total number of different space groups is finite. Accordingly, space groups are classified into 230 types for 3D crystal structures~\cite{hahn1983international}.
The finite space group also imposes strict constraints on specific positions of atoms within the crystal structure, known as Wyckoff positions.

To explicitly encode these symmetry relationships of one space group, crystallography introduces the concept of \emph{Wyckoff positions}, which provide a symmetry-aware representation of fractional coordinates.
Wyckoff positions describe a set of symmetry-equivalent positions within the unit cell~\cite{janner1983wyckoff}, which are determined by the space group transformations. Generally, Wyckoff positions include three elements: multiplicity, Wyckoff letter, and fractional coordinates. For instance, Fig. \ref{fig:datarep} shows the Wyckoff positions for the 2D plain group P4mm.
These Wyckoff positions are labeled using Wyckoff letters from the alphabet, which represent distinct symmetry-equivalent sites. The multiplicity indicates the number of these symmetry-equivalent sites. 
To preserve the symmetry of the crystal structure, all these symmetry-equivalent positions within a Wyckoff site are typically occupied by the same atomic species in ordered crystals.
Fig. \ref{fig:datarep} presents schematic diagrams of the Wyckoff positions, with symmetry-equivalent positions marked by the same color.
Beyond their definition, Wyckoff positions offer distinct advantages for computational modeling, particularly in crystal structure generation tasks. A crystal structure can be fully specified by the atomic species and coordinates within its asymmetric unit, together with the associated space group and Wyckoff positions. All remaining atomic positions in the unit cell are then deterministically generated through symmetry operations. This representation significantly reduces the number of degrees of freedom required to describe a crystal, reducing the likelihood of generating physically invalid or symmetry-breaking structures.

\subsection{Generative Models for Crystalline Materials}

Traditionally, materials discovery heavily relied on intuition, trial-and-error experimentation, and serendipity.  However, the chemical space of crystalline structures is immense, making exhaustive exploration through purely trial-and-error experimental approaches time-consuming and resource-intensive. 
In recent years, deep generative models such as GANs, VAEs, diffusion, flow matching, autoregressive generative models, etc, have offered a promising avenue for accelerating crystalline material discovery~\cite{xie2021crystal,jiao2023crystal,cao2024space,zhao2023physics,miller2024flowmm}.
These deep generative models offer a complementary strategy by enabling rapid and large-scale in silico exploration of candidate crystal structures, which can subsequently be validated using traditional experimental and computational techniques.
According to data representation, these methods fall into two categories: geometric graph-based generation and string-based generation.

\textbf{Graph-Based Generation.} One representative work specifically designed for crystalline materials is CDVAE~\cite{xie2021crystal}. By using the SE(3) invariant graph neural network as the encoder, CDVAE explicitly encodes the geometry graph and its lattice as invariant variables. Conditioning on these invariant variables, CDVAE generates materials in a diffusion process that moves atomic coordinates towards a lower energy state and updates atom types to satisfy bonding preferences between neighbors. 
Based on the CDVAE, researchers have made several extensions. Towards generating stable crystal structures, LCOMs~\cite{qi2023latent} expands on CDVAE to locate the structures with the lowest energy by using gradient-based optimization techniques on the latent variables. Con-CDVAE~\cite{ye2024concdvae} generates crystals' latent variables according to given properties and then yields the corresponding crystal structure by decoding the latent variables.

Early works often used Cartesian coordinate systems to represent and model geometric graphs, which cannot naturally encode the periodicity and symmetry of crystal structures. Recently, a number of studies have used the fractional coordinate system instead of Cartesian coordinate systems to better reflect the symmetry of the underlying lattice. DiffCSP~\cite{jiao2023crystal} utilizes the fractional coordinate system to intrinsically represent crystals and model periodicity. In particular, by employing an equivariant graph neural network for the denoising process, it introduced an equivariant diffusion approach, which conducts joint diffusion on lattices and fractional coordinates to comprehensively capture the crystal geometry. DiffCSP++ \cite{jiao2024space} generates only the unconstrained lattice elements, thereby simplifying the generation process. It further reconstructs atomic fractional coordinates and element types by deriving symmetry-equivalent atoms from a single representative atom through symmetry operations, ensuring that the generated crystals fully comply with space group constraints.

\textbf{String-Based Generation.} Crystalline materials are stored in standard text file formats known as CIFs. By treating CIFs as plain string representations, massive works explore the use of generative language models to generate crystals. 
Cao \textit{et al.}~\cite{cao2024space} introduced CrystalFormer, a transformer-based autoregressive model for space group-controlled crystalline materials generation. In CrystalFormer, the crystalline materials are represented by the Wyckoff letter, chemical elements, and fractional coordinates. To generate new samples, the transformer sequentially samples atom types, coordinates, Wyckoff positions, and lattice parameters. 
Gruver \textit{et al.}~\cite{gruver2024finetuned} showed that fine-tuned LLMs can generate the three-dimensional structure of stable crystals as text. The work converts the crystal lattice, atom identities, and atom positions into strings, and LLaMA-2 is fine-tuned on the strings of inorganic materials. By using string-formatted crystals and task-specific prompting, the work enables unconditional stable materials generation, text-conditioned materials generation, and structural infilling.

\subsection{Evolutionary Algorithms for Molecule Generation}

EAs have been widely adopted for molecular generation due to their gradient-free optimization capability and flexible handling of discrete search spaces\cite{jin2020multi,winter2019efficient}. For example, Jin {\em et al.}~\cite{jin2020multi} proposed a multi-objective molecular generation method based on interpretable substructures. Xie {\em et al.}~\cite{xie2021mars}'s MARS employs Markov chain Monte Carlo sampling to find novel molecules satisfying multiple properties, but requires a large number of evaluation calls. Ji {\em et al.}~\cite{ji2022autodock} proposed AutoDock Koto, combining gradient boosting with differential evolution to efficiently estimate binding affinity while reducing oracle calls. Liu {\em et al.}~\cite{liu2023evolutionary} applied multi-objective EA to antimicrobial peptide discovery, optimizing multiple biological properties simultaneously. Yu {\em et al.}~\cite{yu2024survey} provided a systematic survey on EA-based drug discovery, summarizing existing strategies and open challenges. More recently, MOLLEO~\cite{wang2025efficient} redesigns crossover and mutation operations in EAs by incorporating chemistry-aware LLMs, reducing the need for expensive objective evaluations. Lamole~\cite{wang2026explainable} introduces Group SELFIES as a functional group-level molecular representation for explainable property prediction, whose identified key substructures further guide EA-based molecular optimization. However, these methods remain focused on small molecules and have not been adapted to the periodic and symmetry-constrained structure of crystalline materials.

\section{Methodology}

\subsection{Overview Framework}

\begin{figure*}[t]
  \centering
  \includegraphics[width=\textwidth]{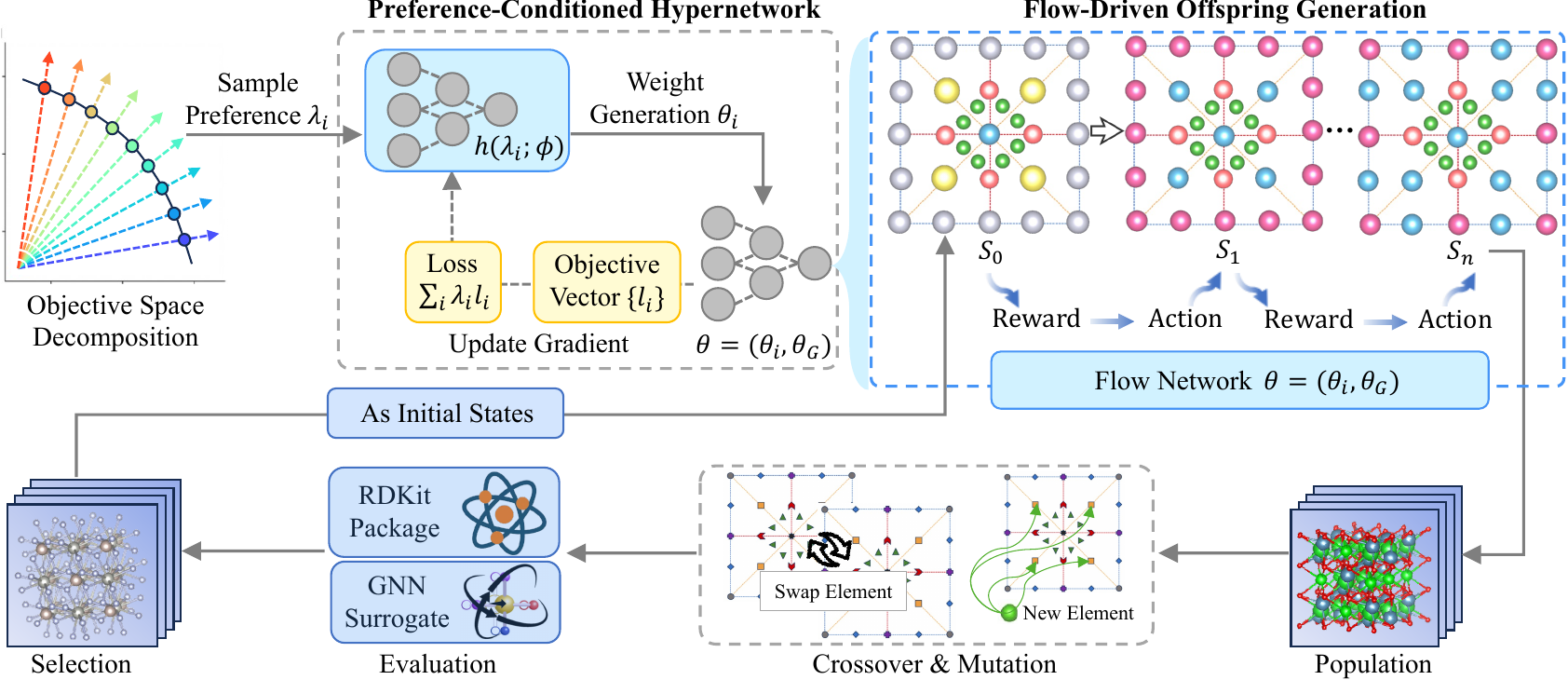}
  \caption{Overall workflow of the proposed framework. At each generation, a preference vector is sampled and conditions a hypernetwork to generate GFlowNet weights, enabling sequential crystal generation biased toward high-reward candidates. The generated structures are evaluated and evolved via crossover, mutation, and non-dominated selection, with the refined population feeding into the next generation.}
  \label{fig:flowEAframework}
\end{figure*}

We propose an evolutionary framework that incorporates a preference-aware generative model as its offspring generation operator.
The key idea is to avoid the conventional approach of training separate generative models for different trade-off preferences, which is computationally prohibitive. Instead, we train a single unified model that can produce generative models conditioned on user-specified preferences, thereby covering the entire objective space efficiently. 

As illustrated in Fig.~\ref{fig:flowEAframework}, our framework operates in an iterative cycle. At each generation, a preference vector is first sampled or specified by the user to define the desired trade-off among objectives. This preference vector is fed into a hypernetwork, which generates the weights of a flow-based generative model on the fly. The flow model then constructs a batch of crystal structures sequentially, with its sampling distribution biased toward high-reward candidates under the scalarized reward function defined by the preference vector.
The generated crystals are subsequently evaluated on their target properties and incorporated into an evolutionary population. Through crossover, mutation, and non-dominated selection, the population is refined over successive generations.

The following parts detail the two key components: the preference-conditioned hypernetwork that enables preference-aware generation, and the flow-driven offspring generation mechanism that learns to construct high-quality crystals. 

\subsection{Preference-Conditioned Hypernetwork}

A common strategy for multi-objective optimization is to decompose the problem into a set of scalar subproblems via scalarization functions~\cite{zhang2007moea}. In this work, we consider the Tchebycheff scalarization~\cite{miettinen1999nonlinear}: \( s_\lambda(x) = \max_i \lambda_i f_i(x) \), where \( \lambda = (\lambda_1, \dots, \lambda_M) \) is a preference vector encoding the desired trade-off among competing objectives.
One could simultaneously obtain candidate solutions according to different scalarizations. However, this approach does not scale efficiently --- one would need to train multiple models separately for each objective preference to cover the objective space.

Our key motivation is to design a unified generative model that can generate candidates according to various preferences. We propose to train a preference-conditioned generative model over a distribution of preferences, where \( \lambda \) is sampled from the simplex \( \mathcal{S}_M = \{ \lambda \in \mathbb{R}^M \mid \sum_i \lambda_i = 1,\ \lambda_i \ge 0 \} \).
Under the assumption of infinite model capacity, training over a distribution of preferences is as powerful as training separate models for each preference~\cite{dosovitskiy2019you}. Nevertheless, the infinite-capacity assumption is extremely strict and rarely holds in practice; therefore, the design of the conditioning mechanism becomes crucial.

\textbf{Hypernetwork Architecture.} We employ a hypernetwork to realize the conditioning mechanism. Hypernetworks are deep neural models that generate the weights of another network, referred to as the target network, as their output~\cite{ha2017hypernetworks}. The generated weights depend on the hypernetwork's input, which allows the training process to be interpreted as jointly learning a family of target networks, each conditioned on a specific input. Let \( h(\cdot; \phi) \) denote the hypernetwork parameterized by \( \phi \in \mathbb{R}^n \), and let \( \theta \) represent the produced target network's parameters. In our implementation, \( h \) is realized as a feedforward network with multiple output heads, each responsible for producing a distinct weight tensor of the target network. Specifically, the preference vector \( \lambda \) is first encoded via a multi-layer perceptron (MLP) to extract features; these features are then passed through fully connected layers to generate a weight matrix for each layer of the produced target network.

In this work, the target network is a GFlowNet~\cite{bengio2021flow}, whose detailed mechanism is described in the next subsection. For now, we briefly describe its parameterization to clarify the conditioning design. In vanilla GFlowNets, the flow predictor \( F_\theta \) is parameterized using a message-passing neural network~\cite{gilmer2017neural} over the state graph, with the prediction head. The prediction head is implemented as MLPs. For brevity, we denote the overall parameters of the GFlowNets as \( \theta = (\theta_{{G}}, \theta_{\text{pred}}) \), where \( \theta_{{G}} \) corresponds to the message-passing neural network weights and \( \theta_{\text{pred}} \) to the prediction head weights.

Training a preference-conditioned GFlowNet can be viewed as learning an agent that executes multiple policies, each corresponding to a different goal (reward function \( R_\lambda \)) defined in the state space \( \mathcal{S} \) and action space \( \mathcal{A} \). We therefore propose to condition only the prediction head weights \( \theta_{\text{pred}} \) using the hypernetwork, while sharing the message-passing neural network weights \( \theta_{G} \) across all preferences to promote more generalizable state representations. More precisely, the hypernetwork \( h(\cdot; \phi) \) takes the preference vector \( \lambda_i \) as input and outputs the prediction head weights \( \theta_{\text{pred}} = \theta_i=h(\lambda_i; \phi) \).

\textbf{Training Objective.} We train the generated weights \( \theta_{\text{pred}} = h(\lambda; \phi) \) to be consistent with the given preference vector \( \lambda \). The training objective for the hypernetwork is to minimize the expected loss over the distribution of preference vectors:
$$
\mathcal{L}_{\text{HN}}(\phi) = \mathbb{E}_{\lambda \in \mathcal{S}_M} \mathbb{E}_{s \in \mathcal{S}} \mathcal{L}_{\text{target}}\big(s,\ R_\lambda,\ \theta(\phi, \lambda)\big),
$$
where \( \mathcal{L}_{\text{target}} \) is the learning objective of the target generative model (detailed in the next subsection), and \( \theta(\phi, \lambda) = (\theta_{G}, h(\lambda; \phi)) \). During training, at each iteration we sample a mini-batch of data and a preference vector \( \lambda \) from a Dirichlet distribution. At inference time, a user-specified preference direction \( \lambda \) is fed into the hypernetwork \( h \), which outputs the corresponding prediction head weights, enabling the target model to generate candidates aligned with that particular trade-off preference.

\subsection{Flow-Driven Offspring Generation with GFlowNets}

We now describe the target network GFlowNets, which serves as the offspring generation operator. GFlowNets aim to learn a stochastic policy \( \pi \) for sequentially constructing crystalline material $\mathbf{M}$, such that the sampling probability satisfies \( \pi(\mathbf{M}) \propto R(\mathbf{M}) \), where \( \mathcal{\mathbf{M}} \) is a compositional space and \( R : \mathcal{\mathbf{M}} \to \mathbb{R}_{\ge 0} \) is a non-negative reward function. The construction of a material $\mathbf{M}$ can be described as a sequence of discrete actions \( a \in \mathcal{A} \), each incrementally modifying a partially built object represented by a state \( s \in \mathcal{S} \). Specifically, the actions include changing the space group and altering the species of atoms at the equivalent positions within the space group.
The process starts from a designated initial state \( s_0 \) and terminates upon taking a special action that signals completion. A complete trajectory is thus denoted as \( \tau = (s_0 \to s_1 \to \cdots \to s_n = \mathbf{M}) \).

\textbf{Markovian Flows.}
Bengio et al.~\cite{bengio2023gflownet} define a trajectory flow \( F : \mathcal{T} \to \mathbb{R}_{\ge 0} \) over the set of all complete trajectories \( \mathcal{T} \), which measures the unnormalized density. The edge flow and state flow are then defined as \( F(s \to s') = \sum_{s \to s' \in \tau} F(\tau) \) and \( F(s) = \sum_{s \in \tau} F(\tau) \), respectively. The trajectory flow \( F \) induces a probability measure \( P(\tau) = \frac{F(\tau)}{\sum_{\tau' \in \mathcal{T}} F(\tau')} \). If the flow \( F \) is Markovian, the forward transition probability can be computed as \( P_F(s'|s) = \frac{F(s \to s')}{F(s)} \).

\textbf{Flow Matching.} A flow is said to be consistent if it satisfies the following flow consistency equation for all \( s \in \mathcal{S} \):
$$
F(s) = \sum_{s' \in \text{Pa}_{\mathcal{G}}(s)} F(s' \to s) = R(s) + \sum_{s'' : s \in \text{Pa}_{\mathcal{G}}(s'')} F(s \to s''),
$$
where \( \text{Pa}_{\mathcal{G}}(s) \) denotes the set of parents of \( s \) in \( \mathcal{G} \). 
GFlowNets approximate the edge flow \( F(s \to s') \) using a neural network \( F_\theta(s, s') \) with sufficient capacity, such that the flow consistency equation is respected upon convergence. To achieve this, Bengio et al.~\cite{bengio2023gflownet} introduce a temporal-difference-like learning objective, termed flow-matching (FM):
$$
\mathcal{L}_{\text{FM}}(s, R, \theta) = \log \left( \frac{\sum_{s' \in \text{Pa}_{\mathcal{G}}(s)} F_\theta(s', s)}{R(s) + \sum_{s'' : s \in \text{Pa}_{\mathcal{G}}(s'')} F_\theta(s, s'')} \right)^2.
$$
One can sample training trajectories using any exploratory policy \( \pi_e \) with full support and obtain a consistent flow \( F_\theta(s, s') \) by minimizing the FM objective. Consequently, the policy derived from this approximate flow, \( \pi_\theta(s'|s) = P_{F_\theta}(s'|s) = \frac{F_\theta(s \to s')}{F_\theta(s)} \), also samples objects \( x \) with probability proportional to the reward \( R(x) \). In practice, training trajectories are sampled from a mixture of the current policy \( P_{F_\theta} \) and a uniform distribution over allowable actions.

\textbf{Preference-Conditioned GFlowNet.} Combining the preference-conditioned hypernetwork with the GFlowNet target network, our complete framework, termed HN-GFN, optimizes the following objective:
$$
\mathcal{L}_{\text{HN-GFN}}(\phi) = \mathbb{E}_{\lambda \in \mathcal{S}_M} \mathbb{E}_{s \in \mathcal{S}} \mathcal{L}_{\text{FM}}\big(s,\ R_\lambda,\ \theta(\phi, \lambda)\big),
$$
where \( \theta(\phi, \lambda) = (\theta_{G}, h(\lambda; \phi)) \). In other words, the hypernetwork \( h \) takes a preference vector \( \lambda \), generates the prediction head weights of the GFlowNet, and the flow-matching objective ensures that the resulting GFlowNet samples candidates with probability proportional to the scalarized reward \( R_\lambda \). By training over a distribution of preferences, our model learns a continuum of policies that can generate diverse candidates across the Pareto front using a single set of parameters.

\subsection{Other Components}

After generating a batch of candidate crystal structures, these candidates undergo a series of evolutionary operations to refine the population. Here, we present the other evolutionary operators incorporated into the framework.

\begin{algorithm}[t]
\caption{Preference-Conditioned Evolutionary Framework}
\label{alg:framework}
\begin{algorithmic}[1]
\Require Population size $N$, number of generations $T$, preference distribution $\mathcal{S}_M$, hypernetwork $h(\cdot; \phi)$, GFlowNet parameters $\theta_{{G}}$
\Ensure Approximated Pareto front $\mathcal{F}$
\State Initialize population $\mathcal{P}_0$ with $N$ random crystal structures
\State Evaluate all individuals in $\mathcal{P}_0$ on all objectives
\For{$t = 1$ to $T$}
    \State Sample preference vector $\lambda \sim \mathcal{S}_M$
    \State $\theta_{\text{pred}} \leftarrow h(\lambda; \phi)$
    \State $\mathcal{C} \leftarrow \text{GFlowNet}(\theta_{G}, \theta_{\text{pred}})$ 
    \State Extract terminal crystals from $\mathcal{C}$
    \For{each crystal $x \in \mathcal{C}$}
        \State Compute fast properties using RDKit descriptors
        \State Predict expensive properties using GNN surrogate 
    \EndFor
    \State $\mathcal{P}_{\text{combined}} \leftarrow \mathcal{P}_{t-1} \cup \mathcal{C}$
    \State Perform non-dominated sorting on $\mathcal{P}_{\text{combined}}$
    \State Select top $N$ individuals as $\mathcal{P}_t$
    \State $\mathcal{O} \leftarrow \emptyset$
    \For{$i = 1$ to $N/2$}
        \State Select two parents $p_1, p_2$ from $\mathcal{P}_t$ via tournament selection
        \State $o_1, o_2 \leftarrow \text{Crossover}(p_1, p_2)$
        \State $o_1 \leftarrow \text{Mutate}(o_1)$, $o_2 \leftarrow \text{Mutate}(o_2)$
        \State $\mathcal{O} \leftarrow \mathcal{O} \cup \{o_1, o_2\}$
    \EndFor
    \State $\mathcal{P}_{t+1} \leftarrow \mathcal{P}_t \cup \mathcal{O}$
    \State Evaluate new individuals in $\mathcal{O}$ on all objectives
\EndFor
\State \Return Non-dominated individuals in $\mathcal{P}_T$
\end{algorithmic}
\end{algorithm}

\textbf{Chromosome Design.} As discussed in the preliminary section, we adopt the fractional coordinate system as the foundation of our chromosome design, rather than describing atomic positions directly in the Cartesian coordinate system. The fractional coordinate system naturally encodes crystallographic symmetries, which avoids optimizing coordinates in Cartesian space and thus improves search efficiency while ensuring structural validity. In this way, a crystal chromosome $\mathbf{M}$ is composed of three components: the lattice matrix $\mathbf{L} = [\boldsymbol{l}_{1}, \boldsymbol{l}_{2}, \boldsymbol{l}_{3}] \in \mathbb{R}^{3 \times 3}$ specifying the lattice vectors, the three lattice angles $\alpha, \beta, \gamma$, the space group, and the Wyckoff positions defined by the space group. Each Wyckoff position describes the fractional coordinates $\mathbf{F} = [\boldsymbol{f}_{1}, \cdots, \boldsymbol{f}_{n}]^{T} \in [0, 1)^{n \times 3}$ of atoms within the unit cell, and the corresponding element types $\mathbf{A}$ occupying that position.

\textbf{Evaluation.} Each generated crystal structure is evaluated on multiple target properties. We adopt a hybrid evaluation strategy: inexpensive properties like density are obtained via the RDKit software package~\cite{landrum2013rdkit}, whereas theoretical calculation --- density functional theory calculation (DFT)-costly properties, e.g., formation energy are approximated by CGCNN~\cite{xie2021crystal}, a graph neural network widely employed in the crystal community. This design enables efficient iteration without sacrificing the reliability of property estimates.

\textbf{Non-dominated Selection.} Following evaluation, we perform non-dominated sorting to identify individuals that lie on the Pareto front. The set of non-dominated individuals from the current generation are preserved and carried forward to the next generation, ensuring that the best-found solutions are never lost.

\textbf{Crossover.} To explore new regions of the search space, we apply a crossover operation that exchanges genetic information between two parent individuals. In our crystal representation, crossover involves swapping elements at specific Wyckoff positions between two parent structures. This operation combines favorable structural motifs from different parents, potentially yielding offspring that inherit beneficial properties from both.

\textbf{Mutation.} To maintain genetic diversity and prevent premature convergence, we apply a mutation operation that introduces random perturbations to individual crystals. Mutation randomly replaces elements at selected Wyckoff positions with alternative elements from the periodic table.

The population for the next generation is formed by combining the preserved non-dominated individuals with a selection of offspring produced by crossover and mutation. This iterative cycle of evaluation, selection, crossover, and mutation continues until a predefined stopping criterion is met, such as reaching a maximum number of generations or achieving convergence in the Pareto front approximation. The overall procedure of our proposed framework is summarized in Algorithm~\ref{alg:framework}.

\section{Experimental Studies}
\subsection{Experimental Setup}

\textbf{Datasets.}
We evaluate our method on two benchmark datasets: MP-20~\cite{jain2013commentary} and Carbon-24~\cite{pickard2020airss}. Both datasets contain fully DFT-relaxed structures, ensuring a consistent reference for evaluation.
MP-20 comprises 45,231 experimentally stable materials from the Materials Project~\cite{jain2013commentary}, with unit cells containing up to 20 atoms. Following Ren et al.~\cite{ren2020inverse}, we apply thermodynamic filtering (energy above convex hull $< 0.08$ eV/atom, formation energy $<  2$ eV/atom) to ensure experimental validity. Unlike prior work, we impose no restriction on the number of unique elements, allowing broader compositional coverage across 89 element types.

Carbon-24 consists of 10,153 carbon allotropes selected as the 10\% lowest-energy structures from 101,529 candidates generated via AIRSS~\cite{pickard2020airss} at 10~GPa. Unit cells contain 6 to 24 carbon atoms, with diamond as the ground-state phase; the remaining metastable structures, while largely unrealizable experimentally, provide challenging test cases for generative models due to their structural diversity.

\textbf{Evaluation Metrics.}
Following established protocols~\cite{xie2021crystal,jiao2023crystal}, we assess the quality of generated crystals using four standard metrics:

\begin{itemize}
\item \emph{Structure Validity (Struc)}: The fraction of generated structures where the minimum interatomic distance exceeds 0.5~\AA, ensuring no unphysically close atomic contacts.
\item \emph{Composition Validity (Comp)}: The fraction of structures with overall charge neutrality, as determined by the SMACT calculation package~\cite{davies2019smact}.
\item \emph{Novelty}: The fraction of valid structures not present in the training set, measuring the model's ability to discover unseen configurations.
\item \emph{Uniqueness}: The fraction of valid structures that are pairwise distinct, assessing the generated diversity.
\end{itemize}

\begin{table}[t]
\centering
\caption{Performance comparison on MP-20 and Carbon-24 datasets.}
\label{tab:SUNresults}
\resizebox{0.48\textwidth}{!}{
\begin{tabular}{ll|cc|ccc}
\hline
\textbf{Data} & \textbf{Method} & \multicolumn{2}{c|}{\textbf{Validity (\%) $\uparrow$}} & \multicolumn{3}{c}{\textbf{Generation Quality (\%) $\uparrow$}} \\
\cline{3-7}
 & & Struc. & Comp. & Novelty & Uniqueness & SUN \\
\hline
\multirow{8}{*}{MP-20}
& ParetoCSP~\cite{omee2024crystal}     & \textbf{100.0} & \textbf{100.0} & 0.00              & 0.01              & 0.00           \\
& CDVAE~\cite{xie2021crystal}         & \underline{99.95} & 81.67       & 94.67             & 98.47             & 93.19          \\
& DiffCSP~\cite{jiao2023crystal}       & 99.88          & \underline{89.94} & \underline{97.29} & \underline{99.68} & \underline{96.87} \\
& DiffCSP++~\cite{jiao2024space}    & 99.61          & 50.68          & 91.26             & 98.20             & 89.28          \\
& CrystalFormer~\cite{cao2025space} & 86.41          & 75.42          & 88.56             & 81.11             & 62.08          \\
& Mattergen~\cite{zeni2025generative}     & \textbf{100.0} & 72.40          & 91.85             & \textbf{100.0}    & 91.85          \\
& ADiT~\cite{joshi2025all}          & 99.70          & 73.90          & 45.68             & 97.69             & 44.48          \\
& \textbf{Ours} & \textbf{100.0} & 89.51          & \textbf{100.0}    & 98.00             & \textbf{98.00} \\
\hline
\multirow{8}{*}{Carbon-24}
& ParetoCSP~\cite{omee2024crystal}     & \textbf{100.0} & --             & 0.00              & 0.00              & 0.00           \\
& CDVAE~\cite{xie2021crystal}         & 98.64          & --             & 0.00              & 0.01              & 0.00           \\
& DiffCSP~\cite{jiao2023crystal}        & \underline{99.93} & --          & \textbf{100.0}    & \underline{87.79} & \underline{87.73} \\
& DiffCSP++\cite{jiao2024space}     & 0.18           & --             & \underline{98.93} & 41.36             & 0.07           \\
& CrystalFormer~\cite{cao2025space} & 86.46          & --             & \textbf{100.0}    & 47.95             & 41.47          \\
& Mattergen~\cite{zeni2025generative}     & 94.70          & --             & 0.20              & 0.30              & 0.06           \\
& ADiT~\cite{joshi2025all}          & 89.59          & --             & 0.00              & 0.10              & 0.00           \\
& \textbf{Ours} & \textbf{100.0} & --             & \textbf{100.0}    & \textbf{98.00}    & \textbf{98.00} \\
\hline
\end{tabular}
}
\end{table}

\begin{figure*}[t]
  \centering
  \makebox[\textwidth][c]{\includegraphics[width=1\textwidth]{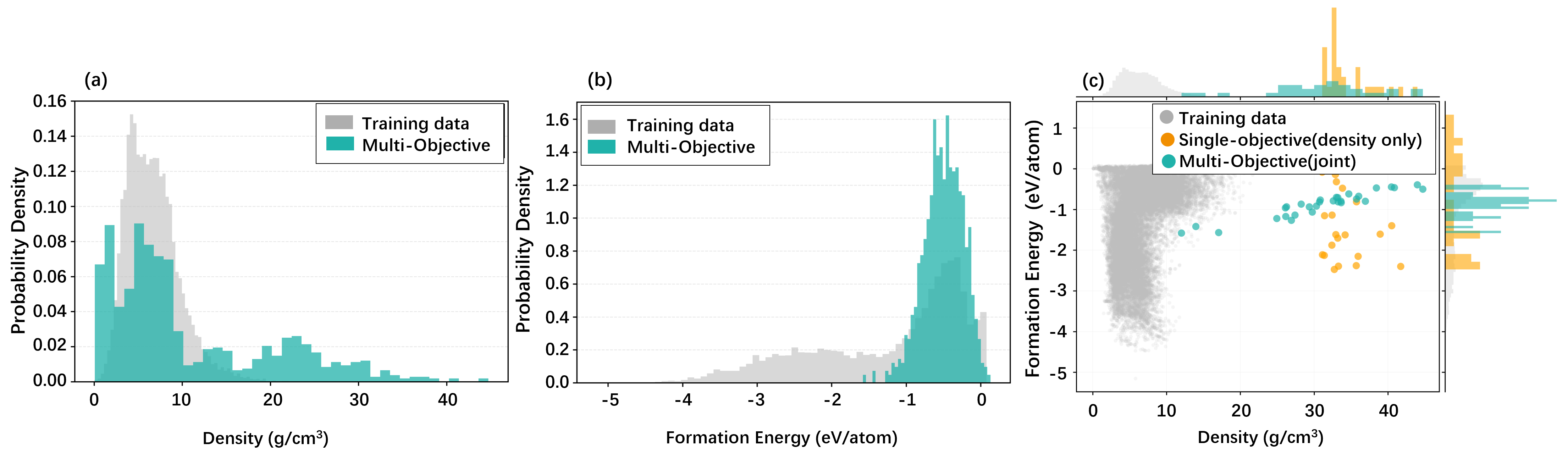}}
  \caption{Density and formation energy distributions before (gray) and after using our proposed multi-objective optimization framework (cyan). (a) Density distribution. (b) Formation energy distribution. (c) Scatter of formation energy vs. density comparing training data, single-objective, and multi-objective optimized structures.}
  \label{fig:multiobjective}
\end{figure*}

\begin{figure*}[t]
  \centering
  \includegraphics[width=\textwidth]{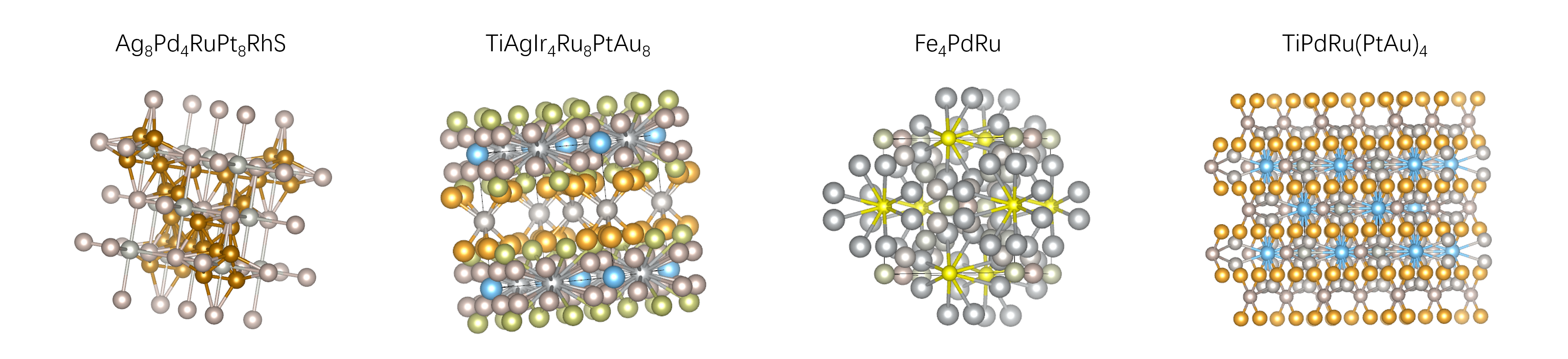}
  \caption{Representative crystal structures generated by our method in the multi‑property optimization task.}
  \label{fig:generated_structures}
\end{figure*}

It is worth noting that we do not report the Coverage metric used in CDVAE, which measures the similarity between generated and reference structures. This is because our objective is not structure reconstruction but the discovery of novel materials. Instead, we adopt Novelty and Uniqueness as more appropriate metrics for this purpose.

Additionally, we report the \emph{SUN} (Stable, Unique, Novel) metric~\cite{xie2021crystal}, which measures the proportion of generated structures that simultaneously satisfy all three criteria. We adapt it by substituting stability with structural validity for practical evaluation, yielding a computable composite indicator.

\textbf{Baselines.}
We compare against representative crystal generation models spanning three methodological families: diffusion-based approaches, which formulate generation as iterative denoising from random initial structures, including CDVAE~\cite{xie2021crystal}, DiffCSP~\cite{jiao2023crystal}, DiffCSP++~\cite{jiao2024space}, and Mattergen ~\cite{zeni2025generative}; Transformer-based autoregressive models, which sequentially predict symmetry-inequivalent atoms, exemplified by CrystalFormer~\cite{cao2025space} and ADiT~\cite{joshi2025all}; and an evolutionary hybrid method, ParetoCSP~\cite{omee2024crystal}, which combines multi-objective genetic algorithm with neural network interatomic potentials.

The proposed framework employs a message-passing neural network with an embedding dimension of 128, six convolutional layers, and a dropout rate of 0.1. During training, the learning rate is set to \(1 \times 10^{-5}\) and the batch size is 128. For trajectory generation, the maximum number of mutation steps is 10, and the sampling temperature is 3.0. For the evolutionary algorithm component, the population size is 50, the number of generations is 100, the mutation rate is set to 0.01, and the crossover rate is set to 0.8. All other algorithm-specific parameters are set to their default values as specified in the original paper.

\subsection{Multi-Property Optimization}

We conduct experiments on multi-property optimization, specifically targeting the simultaneous maximization of material density and minimization of formation energy. These properties are critical for materials design, as high-density materials are desirable for energy storage applications, while low formation energy indicates thermodynamic stability. Our experiments aim to answer two questions: 1) whether our method can generate valid, diverse, and novel structures under multi-objective constraints, and 2) whether the evolutionary optimizer can effectively steer generation toward the desired property regions.

For the first question, we first assess basic generation quality using five metrics: Structure Validity, Composition Validity, Novelty, Uniqueness, and SUN, which measures the proportion of structures satisfying all three criteria simultaneously~\cite{xie2021crystal}. Table~\ref{tab:SUNresults} reports the comparison on MP-20 and Carbon-24 datasets. Our method achieves 100\% structural validity on both datasets and attains 98.00\% SUN on both benchmarks, outperforming all baseline methods. Notably, on MP-20, our method is the only one to achieve 100\% novelty. At the same time, it maintains competitive performance in composition validity at 89.51\% and uniqueness at 98.00\%. On Carbon-24, our approach again attains perfect novelty and achieves the highest uniqueness of 98.00\%, substantially ahead of the second-best method, DiffCSP, which stands at 87.79\%. These findings suggest that our model not only produces valid and diverse crystals but also discovers novel structures that lie beyond the training set distribution.

To answer the second question, we examine whether the generated structures shift toward the desired property regions. Fig.~\ref{fig:multiobjective} compares the property distributions of generated structures (cyan) against the training data (gray). The density distribution of generated structures extends to higher values (beyond 8 g/cm³) compared to the training data (primarily below 7 g/cm³), while the formation energy distribution shifts toward more negative values (below -4 eV/atom), indicating enhanced thermodynamic stability. This distributional shift demonstrates that the evolutionary optimizer, guided by the learned structural prior, successfully explores underrepresented regions of the property space.

\begin{figure}[t]
\centering
\includegraphics[width=0.41\textwidth]{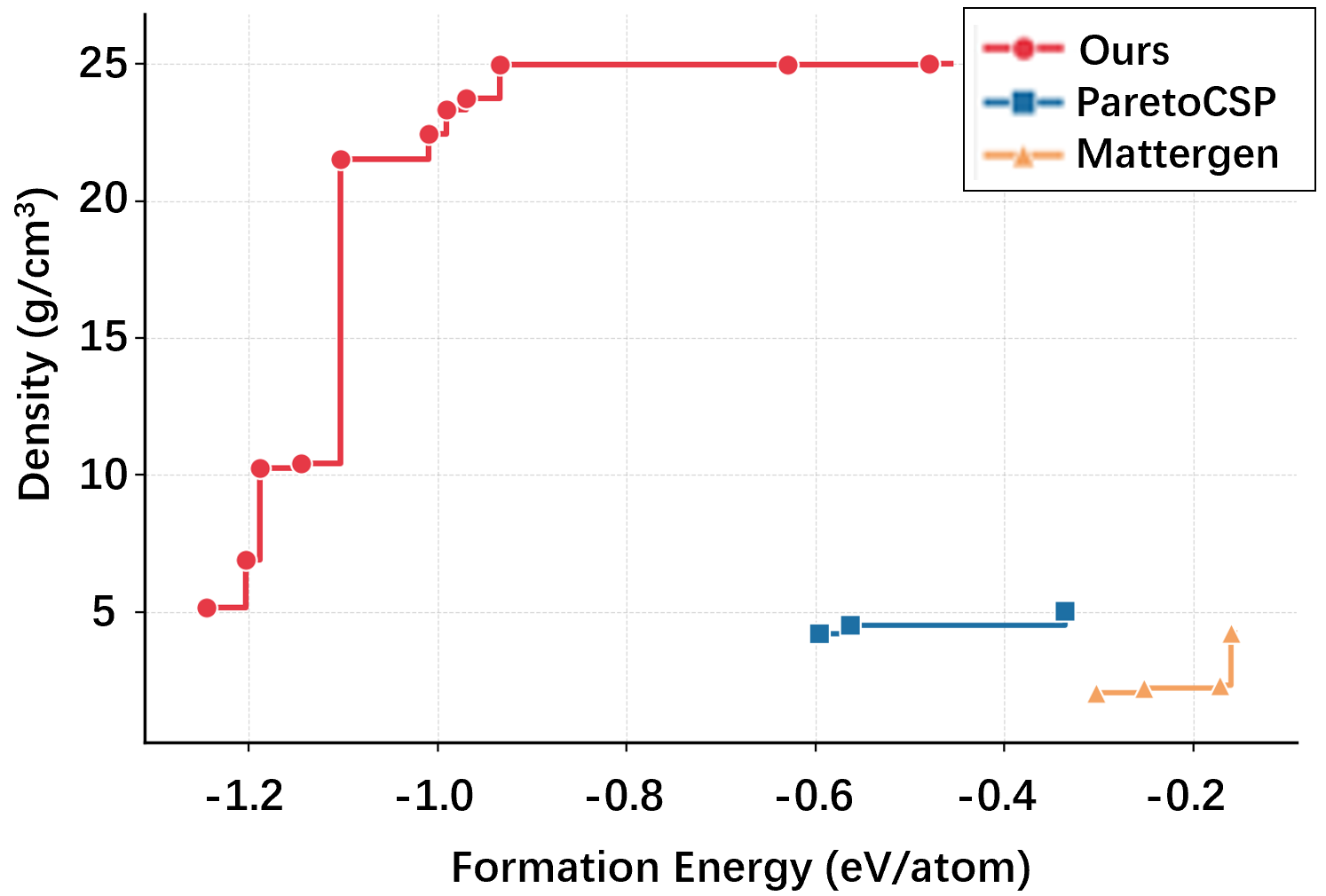}
\vspace{-0.1cm}
\caption{Pareto fronts of different methods for density versus formation energy.}
\label{fig:Paretocurve}
\end{figure}

\begin{table}[t]
\centering
\caption{Performance of space group constrained generation.}
\label{tab:spacegroup}
\small
\setlength{\tabcolsep}{5pt}
\renewcommand{\arraystretch}{0.88}
\resizebox{0.5\textwidth}{!}{
\begin{tabular}{llcccc}
\toprule
\textbf{System} & \textbf{Method} & \textbf{Struc (\%)} & \textbf{Comp (\%)} & \textbf{Novelty (\%)} & \textbf{Uniqueness (\%)} \\
\midrule
\multirow{8}{*}{Triclinic}
    & ParetoCSP~\cite{omee2024crystal}     & 100.00 & 100.00 &   0.00 &   0.02 \\
    & CDVAE~\cite{xie2021crystal}         &  99.96 &  81.48 &  94.70 &  98.57 \\
    & DiffCSP~\cite{jiao2023crystal}       &  99.60 &  90.10 &  94.85 &  95.87 \\
    & DiffCSP++\cite{jiao2024space}     & 100.00 &  66.67 &  99.28 &  68.13 \\
    & CrystalFormer~\cite{cao2025space} &  92.31 &  72.03 & 100.00 &  80.19 \\
    & Mattergen~\cite{zeni2025generative}     & 100.00 &  72.21 &  92.46 & \textbf{100.00} \\
    & ADiT~\cite{joshi2025all}          &  99.68 &  73.05 &  45.84 &  97.96 \\
    & \textbf{Ours} & \textbf{100.00} & \textbf{100.00} & \textbf{100.00} & 94.70 \\
\midrule
\multirow{8}{*}{Monoclinic}
    & ParetoCSP~\cite{omee2024crystal}     &      - &      - &      - &      - \\
    & CDVAE~\cite{xie2021crystal}         &      - &      - &      - &      - \\
    & DiffCSP~\cite{jiao2023crystal}       &      - &      - &      - &      - \\
    & DiffCSP++\cite{jiao2024space}     & 100.00 &  54.68 &  94.16 &  99.47 \\
    & CrystalFormer~\cite{cao2025space} &  98.60 &  83.22 &  94.29 &  74.06 \\
    & Mattergen~\cite{zeni2025generative}     & 100.00 &  76.00 &  89.47 & 100.00 \\
    & ADiT~\cite{joshi2025all}          &      - &      - &      - &      - \\
    & \textbf{Ours} & \textbf{100.00} & \textbf{100.00} & \textbf{100.00} & \textbf{100.00} \\
\midrule
\multirow{8}{*}{Orthorhombic}
    & ParetoCSP~\cite{omee2024crystal}     &      - &      - &      - &      - \\
    & CDVAE~\cite{xie2021crystal}         &      - &      - &      - &      - \\
    & DiffCSP~\cite{jiao2023crystal}       &      - &      - &      - &      - \\
    & DiffCSP++\cite{jiao2024space}     &  99.95 &  44.88 &  91.93 &  99.22 \\
    & CrystalFormer~\cite{cao2025space} &  94.41 &  \textbf{90.91} &  88.43 &  65.27 \\
    & Mattergen~\cite{zeni2025generative}     & 100.00 &  61.96 &  82.46 & 100.00 \\
    & ADiT~\cite{joshi2025all}          &      - &      - &      - &      - \\
    & \textbf{Ours} & \textbf{100.00} & 81.10 & \textbf{100.00} & \textbf{100.00} \\
\midrule
\multirow{8}{*}{Tetragonal}
    & ParetoCSP~\cite{omee2024crystal}     &      - &      - &      - &      - \\
    & CDVAE~\cite{xie2021crystal}         &      - &      - &      - &      - \\
    & DiffCSP~\cite{jiao2023crystal}       &      - &      - &      - &      - \\
    & DiffCSP++\cite{jiao2024space}     &  99.94 &  53.70 &  92.12 &  99.61 \\
    & CrystalFormer~\cite{cao2025space} &  25.87 &  81.12 & 100.00 &  76.14 \\
    & Mattergen~\cite{zeni2025generative}     & 100.00 &  72.97 &  96.30 & \textbf{100.00} \\
    & ADiT~\cite{joshi2025all}          &      - &      - &      - &      - \\
    & \textbf{Ours} & \textbf{100.00} & \textbf{93.40} & \textbf{100.00} & 99.14 \\
\midrule
\multirow{8}{*}{Trigonal}
    & ParetoCSP~\cite{omee2024crystal}     &      - &      - &      - &      - \\
    & CDVAE~\cite{xie2021crystal}         &      - &      - &      - &      - \\
    & DiffCSP~\cite{jiao2023crystal}       &      - &      - &      - &      - \\
    & DiffCSP++\cite{jiao2024space}     &  98.99 &  52.11 &  92.78 &  99.56 \\
    & CrystalFormer~\cite{cao2025space} &  97.90 &  21.68 &  80.77 &  29.77 \\
    & Mattergen~\cite{zeni2025generative}     & 100.00 &  74.82 &  95.73 & 100.00 \\
    & ADiT~\cite{joshi2025all}          &      - &      - &      - &      - \\
    & \textbf{Ours} & \textbf{100.00} & \textbf{100.00} & \textbf{100.00} & \textbf{100.00} \\
\midrule
\multirow{8}{*}{Hexagonal}
    & ParetoCSP~\cite{omee2024crystal}     &      - &      - &      - &      - \\
    & CDVAE~\cite{xie2021crystal}         &      - &      - &      - &      - \\
    & DiffCSP~\cite{jiao2023crystal}       &      - &      - &      - &      - \\
    & DiffCSP++\cite{jiao2024space}     & 100.00 &  58.76 &  90.87 &  99.40 \\
    & CrystalFormer~\cite{cao2025space} &  95.80 &  \textbf{86.71} &  81.25 &  65.20 \\
    & Mattergen~\cite{zeni2025generative}*    & 100.00 &  84.78 &  84.62 & 100.00 \\
    & ADiT~\cite{joshi2025all}          &      - &      - &      - &      - \\
    & \textbf{Ours} & \textbf{100.00} & 85.50 & \textbf{100.00} & \textbf{100.00} \\
\midrule
\multirow{8}{*}{Cubic}
    & ParetoCSP~\cite{omee2024crystal}     &      - &      - &      - &      - \\
    & CDVAE~\cite{xie2021crystal}         &      - &      - &      - &      - \\
    & DiffCSP~\cite{jiao2023crystal}       &      - &      - &      - &      - \\
    & DiffCSP++\cite{jiao2024space}     &  98.89 &  43.00 &  86.26 &  97.58 \\
    & CrystalFormer~\cite{cao2025space} & 100.00 &  92.31 &  82.46 &  59.19 \\
    & Mattergen~\cite{zeni2025generative}     & 100.00 &  85.71 & 100.00 & 100.00 \\
    & ADiT~\cite{joshi2025all}          &      - &      - &      - &      - \\
    & \textbf{Ours} & \textbf{100.00} & \textbf{94.10} & \textbf{100.00} & \textbf{100.00} \\
\bottomrule
\multicolumn{6}{l}{\footnotesize ``-'' indicates that the model failed to generate valid structures under this setting.} \\
\end{tabular}}
\end{table}

We further investigate the trade-off between the two objectives by comparing single-objective and multi-objective optimization in Fig.~\ref{fig:multiobjective}. The single-objective approach (yellow points) yields high-density structures but with unfavorable formation energies, whereas multi-objective optimization (green points) discovers structures along the Pareto front that achieve better balance. These results underscore a key advantage of our framework: it enables joint optimization of multiple properties rather than sacrificing one objective for another, a critical requirement for real-world materials design where competing criteria must be balanced.

We further compare the multi-objective performance of our method against two strong baselines: ParetoCSP, an evolutionary approach, and MatterGen, a state-of-the-art deep generative model. As shown in Fig.~\ref{fig:Paretocurve}, our method explores a substantially broader Pareto front and achieves more favorable trade-offs between density and formation energy. The baseline methods, by contrast, cannot effectively optimize both objectives simultaneously. In addition, our generated candidates exhibit clear Pareto dominance over those produced by the other methods.
Finally, Fig.~\ref{fig:generated_structures} visualizes representative crystal structures generated by our method, illustrating the structural diversity and complexity achieved.

\begin{figure}[t]
\centering
\includegraphics[width=0.41\textwidth]{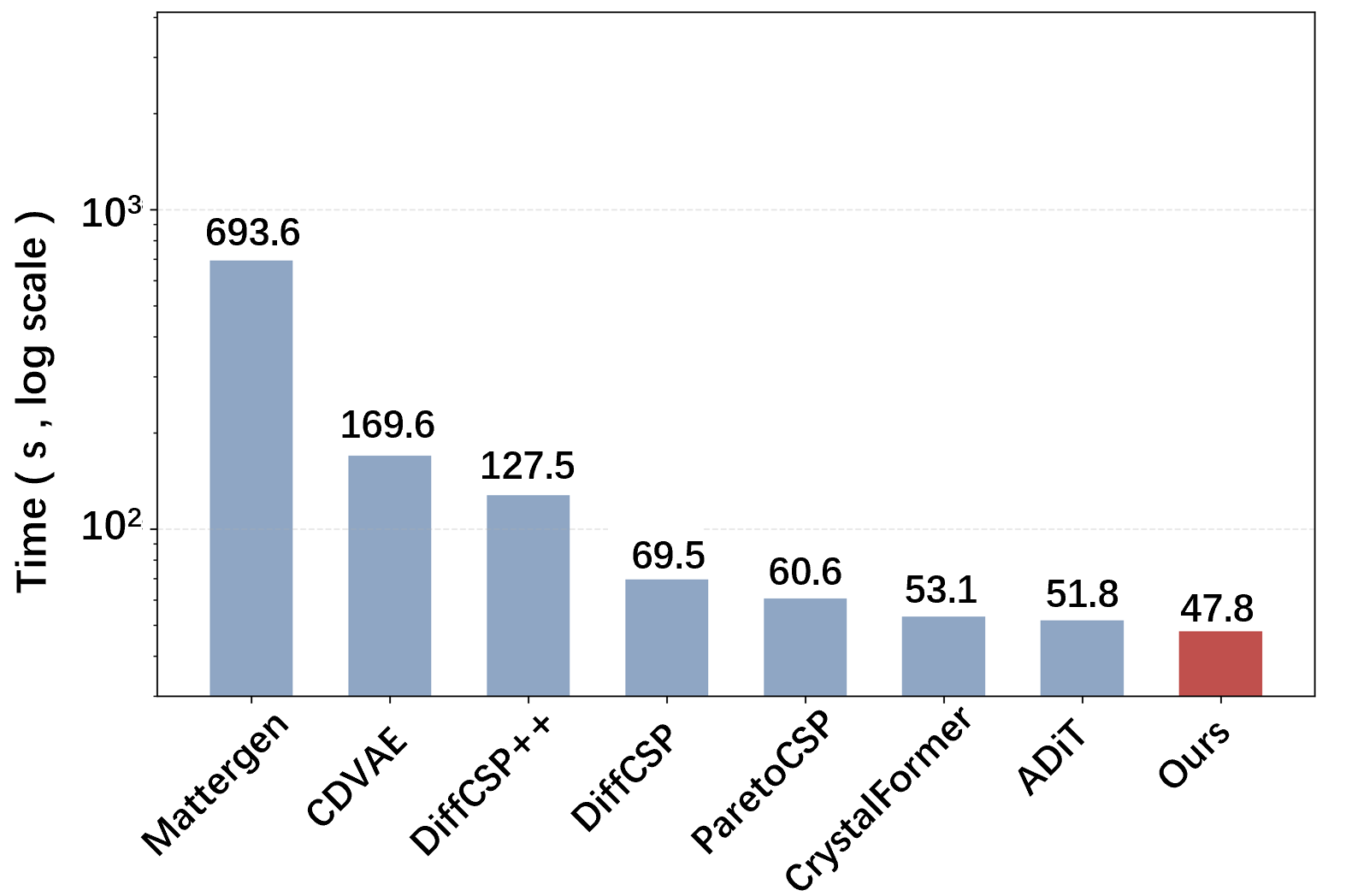}
\caption{The time required for various algorithms to generate 100 crystal structures.}
\label{fig:generation_time_log}
\end{figure}

\textbf{Computational Efficiency.} To demonstrate the practical utility of our method, we compare the time required to generate 100 crystal structures across different models on the MP-20 dataset. Fig. ~\ref{fig:generation_time_log} reports the generation time of each method. Our method achieves the fastest speed at 47.8 seconds, outperforming all baselines, including CrystalFormer (53.1s), DiffCSP (69.5s), DiffCSP++ (127.5s), CDVAE (169.9s), and Mattergen (693.6s). This result demonstrates that our approach combines high generation quality with excellent computational efficiency, making it practical for large-scale crystal structure generation tasks.

\subsection{Structure Constrained Discovery}

\begin{figure*}[t]
  \centering
  \includegraphics[width=\textwidth]{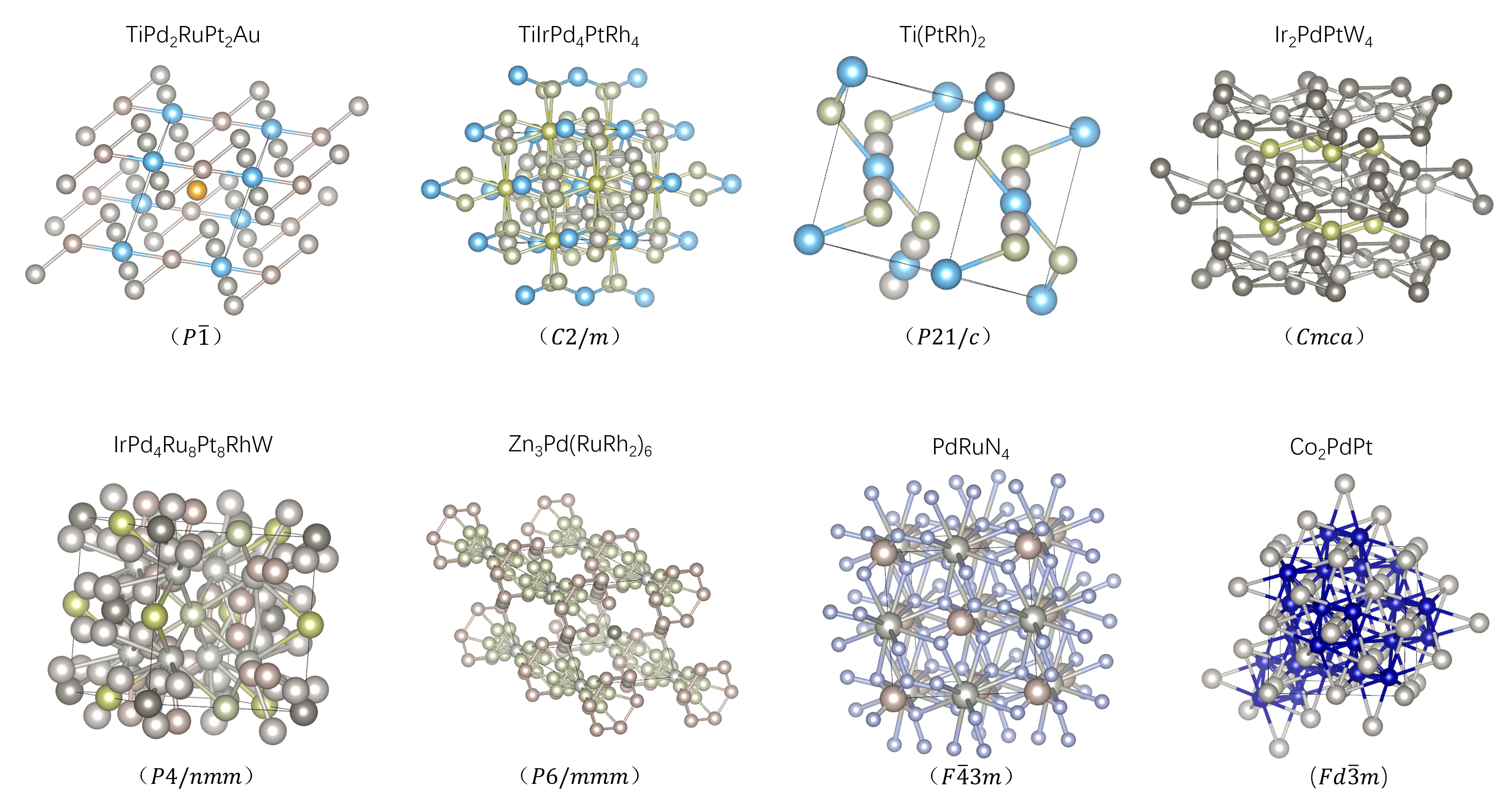}
  \caption{Representative crystal structures generated by our method in the space group constrained task. The specified space group constraint for each structure is labeled below the corresponding panel.}
  \label{fig:specific spacegroup}
\end{figure*}

Our method supports constrained generation under specified space groups or crystal systems. This capability is valuable in materials design because target properties such as piezoelectricity, topological insulation, and nonlinear optical response often depend on specific symmetry attributes, whether at the space-group level or the broader crystal-system level. In our experiments, we evaluate whether the framework can reliably produce structures that are valid, diverse, and novel while strictly respecting the imposed structure constraints.

Our method naturally enforces structural constraints by simply omitting any actions that would modify the target structure. We begin by quantitatively evaluating its generation performance under specified crystal systems.

Table~\ref{tab:spacegroup} reports the performance of our method across all seven crystal systems, with comparisons against baseline models. Our method achieves 100\% structural validity and 100\% novelty across every system. Composition validity ranges from 81.1\% to 100\%, and uniqueness ranges from 94.1\% to 100\%. Many baseline methods, marked by dashes, fail to produce any valid structures under certain space group constraints, which underscores the inherent difficulty of this task. In contrast, our method maintains robust performance across all systems. It performs particularly well in Triclinic, with 100\% composition validity and 100\% uniqueness, as well as in Tetragonal and Hexagonal, where uniqueness reaches 100\% and 100\%, respectively. 

\begin{table}[htbp]
\centering
\caption{Performance of element-constrained generation.}
\label{tab:element_constrained}
\small
\setlength{\tabcolsep}{5pt}
\renewcommand{\arraystretch}{0.88}
\resizebox{0.49\textwidth}{!}{
\begin{tabular}{llccc}
\toprule
\textbf{Elements} & \textbf{Method} & \textbf{Validity (\%)} & \textbf{Novelty (\%)} & \textbf{Uniqueness (\%)} \\
\midrule
\multirow{8}{*}{Mg Ca Ti O}
    & ParetoCSP~\cite{omee2024crystal}     & 100.00 &   0.00 &   0.00 \\
    & CDVAE~\cite{xie2021crystal}         &      - &      - &      - \\
    & DiffCSP~\cite{jiao2023crystal}       &      - &      - &      - \\
    & DiffCSP++\cite{jiao2024space}    &      - &      - &      - \\
    & CrystalFormer~\cite{cao2025space} &  96.50 &  69.70 &  54.55 \\
    & Mattergen~\cite{zeni2025generative}     & 100.00 &  97.91 &  15.66 \\
    & ADiT~\cite{joshi2025all}          &      - &      - &      - \\
    & \textbf{Ours} & \textbf{100.00} & \textbf{100.00} & \textbf{60.80} \\
\midrule
\multirow{8}{*}{La Sr Ti O}
    & ParetoCSP~\cite{omee2024crystal}     & 100.00 &   0.00 &   0.00 \\
    & CDVAE~\cite{xie2021crystal}         &      - &      - &      - \\
    & DiffCSP~\cite{jiao2023crystal}       &      - &      - &      - \\
    & DiffCSP++\cite{jiao2024space}     &      - &      - &      - \\
    & CrystalFormer~\cite{cao2025space} &  96.50 &  58.82 &  54.71 \\
    & Mattergen~\cite{zeni2025generative}     & 100.00 &  97.49 &  13.58 \\
    & ADiT~\cite{joshi2025all}          &      - &      - &      - \\
    & \textbf{Ours} & \textbf{100.00} & \textbf{100.00} & \textbf{59.30} \\
\midrule
\multirow{8}{*}{Ba Ca Zr O}
    & ParetoCSP~\cite{omee2024crystal}     & 100.00 &   0.00 &   0.00 \\
    & CDVAE~\cite{xie2021crystal}         &      - &      - &      - \\
    & DiffCSP~\cite{jiao2023crystal}       &      - &      - &      - \\
    & DiffCSP++\cite{jiao2024space}     &      - &      - &      - \\
    & CrystalFormer~\cite{cao2025space} &  95.80 &  68.00 &  56.00 \\
    & Mattergen~\cite{zeni2025generative}     & 100.00 &  81.50 &  12.60 \\
    & ADiT~\cite{joshi2025all}          &      - &      - &      - \\
    & \textbf{Ours} & \textbf{100.00} & \textbf{100.00} & \textbf{61.90} \\
\midrule
\multirow{8}{*}{Li Fe Ni O}
    & ParetoCSP~\cite{omee2024crystal}     & 100.00 & 100.00 &   3.91 \\
    & CDVAE~\cite{xie2021crystal}         &      - &      - &      - \\
    & DiffCSP~\cite{jiao2023crystal}       &      - &      - &      - \\
    & DiffCSP++\cite{jiao2024space}     &      - &      - &      - \\
    & CrystalFormer~\cite{cao2025space} &  96.50 &  52.78 &  52.78 \\
    & Mattergen~\cite{zeni2025generative}     & 100.00 &  61.08 &  15.33 \\
    & ADiT~\cite{joshi2025all}          &      - &      - &      - \\
    & \textbf{Ours} & \textbf{100.00} & \textbf{100.00} & \textbf{61.20} \\
\bottomrule
\multicolumn{5}{l}{\footnotesize ``-'' indicates that the model failed to generate valid structures under this setting.} \\
\end{tabular}}
\end{table}

We further examine whether the model truly respects the imposed space group constraints. Fig.~\ref{fig:specific spacegroup} presents representative crystal structures generated under different space groups. In each case, the expected symmetry features of the corresponding crystal system are clearly exhibited, indicating that our generation process consistently preserves the specified space group symmetry.

\begin{figure*}[t]
  \centering
  \includegraphics[width=\textwidth]{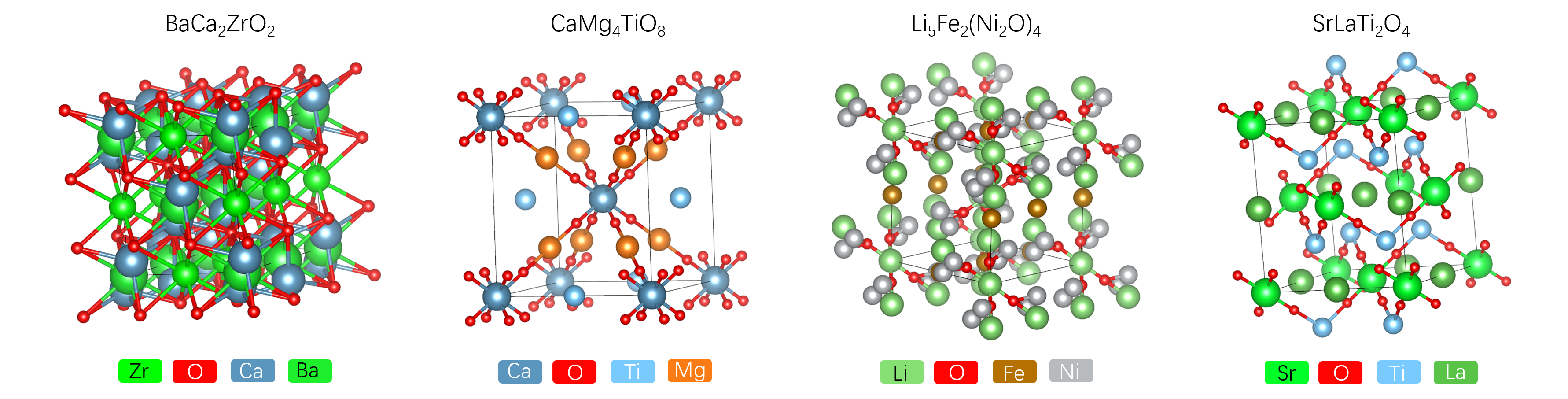}
  \caption{Representative crystal structures generated by our method in the element-constrained task. The specified element composition for each structure is labeled below the corresponding panel.}
  \label{fig:specific elements}
\end{figure*}

\begin{figure}[t]
\centering
\includegraphics[width=0.42\textwidth]{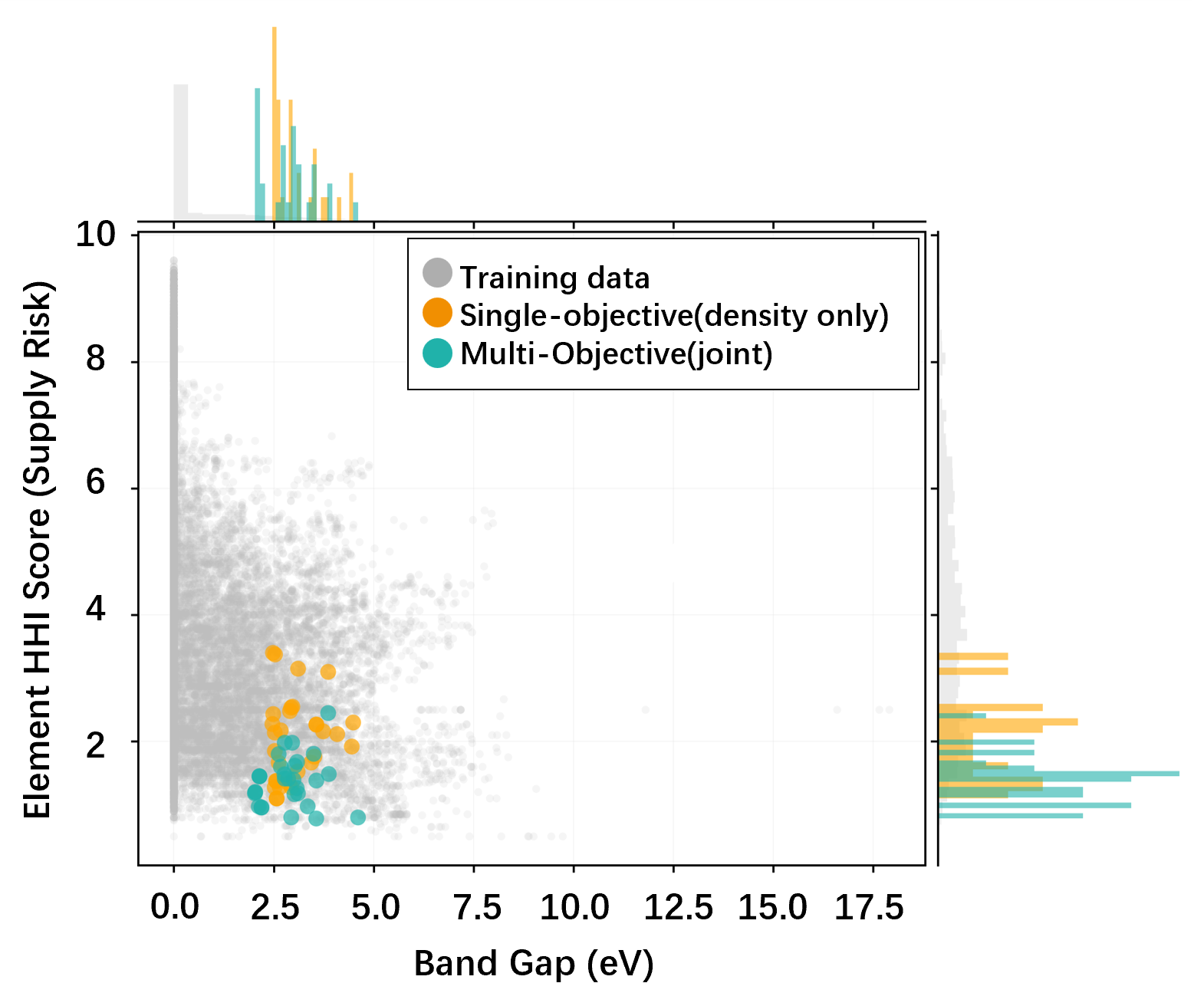}
\caption{Scatter of HHI score vs. band gap comparing training data, single-objective, and multi-objective optimized structures in the supply chain risk optimization task.}
\label{fig:bandgap_hhi}
\end{figure}

\subsection{Composition Constrained Discovery}

In addition to structure constraints, our method supports generation of crystal structures with specified elemental compositions, enabling targeted exploration of specific chemical systems.  Table~\ref{tab:element_constrained} reports the performance across four quaternary oxide systems. Our method achieves 100\% validity and 100\% novelty across all tested compositions, with uniqueness scores ranging from 59.3\% to 61.9\%. Notably, most baseline methods (indicated by ``-'') fail to generate any valid structures under elemental constraints, underscoring the difficulty of this task. Among the baselines, MatterGen achieves high validity and composition validity but suffers from very low uniqueness, indicating severe mode collapse. CrystalFormer maintains moderate performance but falls short of our method in both validity and novelty. Our method achieves the best overall trade-off, combining perfect validity and novelty with strong diversity.

\begin{figure*}[t]
  \centering
  \includegraphics[width=\textwidth]{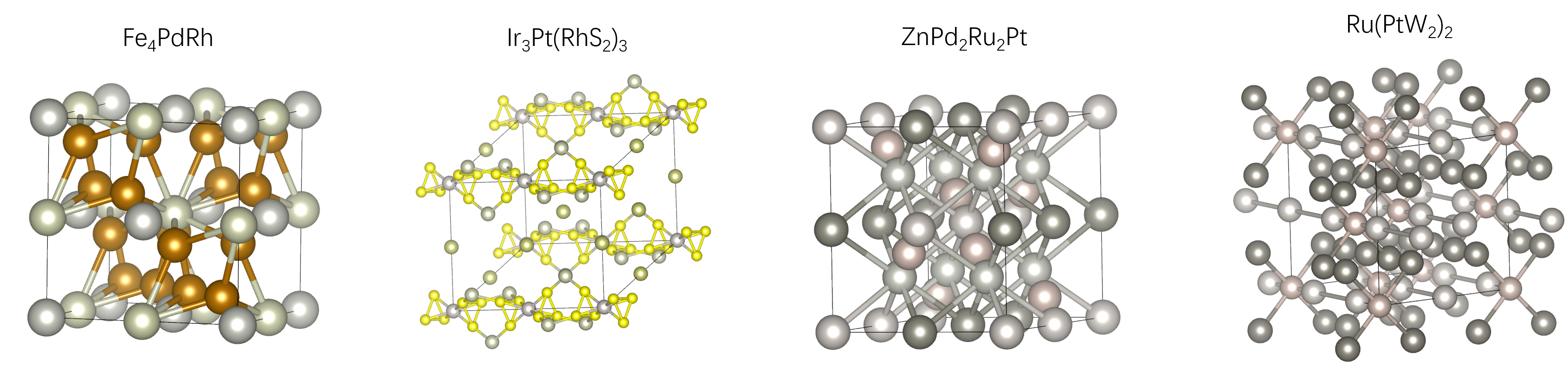}
  \caption{Representative crystal structures generated by our method in the supply chain risk optimization task.}
  \label{fig:overlap_verification}
\end{figure*}

Fig.~\ref{fig:specific elements} visualizes representative structures generated under elemental constraints. The structures exhibit diverse coordination environments and bonding patterns characteristic of their respective chemical systems, confirming that our method generates chemically meaningful structures while respecting the specified composition.

Together with structure constrained discovery, the elemental composition constraint provides researchers with powerful tools for targeted materials discovery. This dual constraint capability distinguishes our method from existing generative models and enables more directed exploration of the chemical space for materials with desired properties.

\subsection{Application: Supply Chain Risk Optimization}

The growing demand for renewable energy technologies, such as solar cells and power electronics, has intensified the need for wide-band-gap semiconductors. However, many high-performance candidates rely on rare or geographically concentrated elements, which introduces significant supply chain vulnerabilities. To address this challenge, we conduct an experiment that simultaneously optimizes electronic properties and supply chain risk. Specifically, we target the maximization of band gap while minimizing the Herfindahl-Hirschman Index (HHI)~\cite{theler2020materials}, a metric that quantifies supply chain vulnerability based on the geographic concentration of element production. Lower HHI scores indicate more diversified and secure supply chains. Our goal is to assess whether the framework can generate wide-band-gap materials while avoiding reliance on rare earth or supply-constrained elements, a critical capability for developing economically viable and sustainable materials.

Fig.~\ref{fig:bandgap_hhi} compares single-objective optimization (maximizing band gap only, red) with multi-objective optimization (simultaneously maximizing band gap and minimizing HHI, blue), overlaid on the training data distribution (gray). The training data is concentrated in the moderate HHI range (0.15--0.25), reflecting the prevalence of materials containing commonly used but geographically concentrated elements. Single-objective optimization produces wide-band-gap semiconductors (4--5 eV) but with high HHI values (0.20--0.30), indicating reliance on rare earth or critical elements. In contrast, our proposed multi-objective optimization successfully identifies materials along the Pareto front that achieve equally wide band gaps (4--5 eV) while maintaining low supply chain risk (HHI $<$ 0.15). These materials predominantly utilize earth-abundant elements such as Si, Al, Mg, Ca, and Ti, avoiding critical elements like Ga, In, or rare earths. This result confirms that our method can explicitly incorporate sustainability constraints into the generative process without sacrificing electronic performance.

A potential concern is that some optimized structures in the scatter plot appear to overlap with the training data distribution in property space, raising the question of whether these are truly novel or merely reproductions of training samples. To address this, we visualize representative crystal structures from the overlapping region in Fig.~\ref{fig:overlap_verification}. The structural comparison confirms that despite having similar band gap and HHI values, the generated structures exhibit distinct atomic arrangements and crystal symmetries compared to the training data, demonstrating that our method generates genuinely novel materials rather than memorizing the training set.

The ability to explicitly incorporate supply chain constraints into the generative process represents a significant advancement beyond purely performance-focused materials discovery. By enabling simultaneous optimization of electronic properties and sustainability criteria, our framework addresses a key challenge in translating computational predictions to real-world applications—namely, ensuring that discovered materials are not only functionally superior but also economically viable and geopolitically sustainable.

\section{Conclusion}

In this work, we have proposed a flow-driven evolutionary framework for multi-property crystal material design. The core idea is to integrate a flow-based generative model into the evolutionary loop as an offspring generation operator, enabling efficient and physically meaningful exploration of the chemical space. Unlike conventional evolutionary algorithms that rely on random mutations and crossover without physics awareness, our approach leverages data-driven priors to produce structurally valid candidates with substantially improved computational efficiency. Furthermore, we have incorporated space-group-based symmetry constraints directly into the search space, ensuring that the generated structures respect fundamental crystallographic rules and maintain high structural validity.
To address multi-property optimization, we have developed a preference-conditioned hypernetwork that dynamically adapts flow models to arbitrary objective preferences. This design eliminates the need for training separate models for each target combination, which was a common bottleneck in prior generative approaches, and facilitates diverse generation across conflicting objectives. 

We have evaluated our framework on three practical tasks: multi-property optimization, composition and structural constrained generation, and supply chain risk minimization. Experimental results demonstrate that our method consistently outperforms both evolutionary baselines and state-of-the-art generative models. It achieves competitive validity, novelty, and diversity while offering fine-grained controllability over physical and economic constraints. Particularly, in the simultaneous optimization of band gap and supply chain risk, our framework identifies wide-gap materials that avoid reliance on rare-earth or supply-constrained elements, underscoring its practical relevance for sustainable materials development.
\bibliography{IEEEreferences}
\bibliographystyle{IEEEtran}

\end{document}